\pdfoutput=1
\documentclass[10pt,twocolumn,letterpaper]{article}

\usepackage[pagenumbers]{cvpr}

\usepackage{bm}
\usepackage{array}
\usepackage{multirow}
\usepackage{cuted}

\definecolor{cvprblue}{rgb}{0.21,0.49,0.74}
\usepackage[pagebackref,breaklinks,colorlinks,allcolors=cvprblue]{hyperref}

\title{\textbf{MetricBridge}: Metric State Readout from a Frozen Embodied Model\\ for Multi-Embodiment Manipulation}

\author{
Xiwen Chen$^{1,2,*}$ \quad
Zelin Li$^{1,*}$ \quad
Zhiruo Zhou$^{1,3,*}$ \quad
Yinghao Wang$^{4}$ \quad
Xiaojun Zhu$^{1}$ \quad
Houde Liu$^{1}$\\[4pt]
$^{1}$Tsinghua University \qquad
$^{2}$Shanghai Jiao Tong University \\
$^{3}$Wuhan University of Technology \qquad
$^{4}$Harbin Institute of Technology \\[2pt]
{\small $^{*}$Equal contribution}
}

\begin{document}
\maketitle

\begin{strip}
\centering
\includegraphics[width=0.9\textwidth]{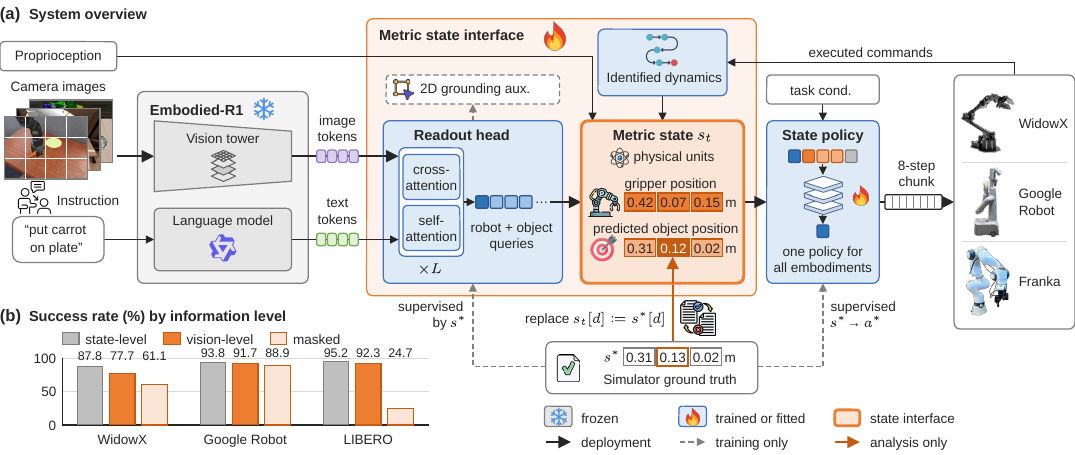}
\captionsetup{hypcap=false}
\captionof{figure}{MetricBridge overview. (a)~A readout head estimates states in physical units from frozen model features. A dynamics prediction module provides controller states unavailable from images, and one shared policy converts the combined state into action sequences for three robot types. (b)~Success with different state inputs on the same episodes in our development suites; values in Table~\ref{tab:ablation}.}
\captionsetup{hypcap=true}
\label{fig:system}
\end{strip}

\begin{abstract}
Robot manipulation depends on metric state: object and end-effector
positions and orientations in physical units. Vision-language-action models
encode this information in latent features, making state errors difficult to
measure or link to failures. We present MetricBridge, the first metric state
interface between a frozen embodied vision-language model and a shared
multi-embodiment policy. A lightweight readout head estimates state from the
frozen model's features. A dynamics prediction module, learned autonomously
from positions, provides controller states unavailable from images. A shared
policy converts these states into short action sequences (action chunks)
for three robot types. With only 17M trainable parameters (0.4\% of the
frozen 4B backbone), checkpoints trained with the same setup cover four
benchmark suites under official protocols. Replacing state estimates with
ground truth one component at a time links the WidowX performance loss to
the grasped object's pose. MetricBridge achieves state-of-the-art success
on WidowX (77.8\%) and Google Robot Variant Aggregation (75.9\%) among
simulator-trained methods that use no reinforcement learning or test-time
search, matching or exceeding several recent systems fine-tuned on
real-robot data. Without training on perturbed data, it reaches 55.2\% on
the LIBERO-Plus robot-initial-state tests, well above the highest official
leaderboard score. On a real robot arm, initializing from simulation-trained
weights raises success from 57.6\% to 78.8\% compared with training from
scratch across five tasks, bridging the sim-to-real gap and generalizing
to a task absent from simulation.
\end{abstract}

\section{Introduction}
In 1799, France introduced a common length standard by placing a platinum
bar in its national archives, amid an estimated 250,000 local units of
measure \cite{alder2002}. Robot learning also lacks a common state
representation in physical units. Vision-language-action models
\cite{rt2_2023,openvla2024,octo2024} map camera images and language
instructions directly to actions, often also using robot sensor readings
(proprioception) as input tokens \cite{pi0_2024,rdt1b_2024,lingbotvla2026}.
The geometry used to choose actions remains encoded in latent features
without physical units. Action formats also differ: OpenVLA divides each
action component's 1st-99th percentile range into 256 levels
\cite{openvla2024}, whereas RDT-1B aligns physical units \cite{rdt1b_2024}.
These systems implicitly rely on metric state: the positions and
orientations of manipulated objects and the end effector (the robot's
gripper), in physical units. Because state estimation is part of action prediction, this state
is not reported or evaluated separately. A policy can therefore pass
offline checks yet fail because of a small state error.

\begin{figure*}[t]
\centering
\includegraphics[width=0.9\textwidth]{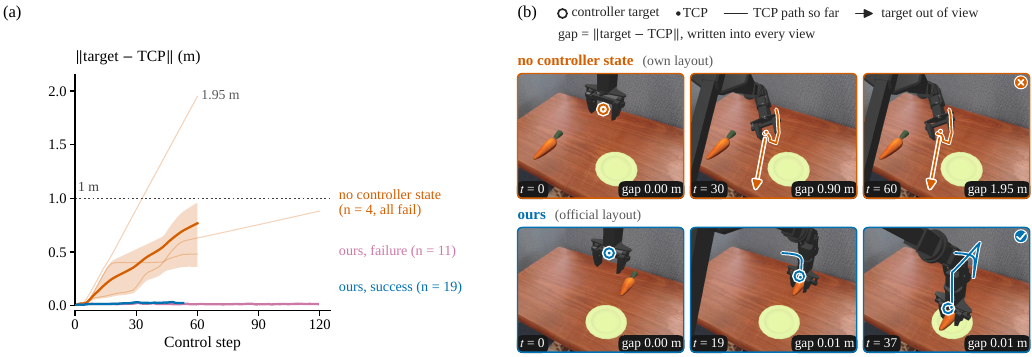}
\caption{Distance between the controller target and the tool center point (TCP), measured in world coordinates. (a)~Distance over control steps (mean and interquartile range). (b)~Top: an earlier policy without controller-state input, tested on a development layout; its target keeps moving down after the gripper stops. Bottom: the deployed system on an official test layout; its target stays near the gripper.}
\label{fig:drift}
\end{figure*}

This creates two diagnostic problems. First, end-to-end policies encode
object poses in latent features, without explicit position or orientation
components to measure or replace at test time. Second, offline metrics
poorly predict success during execution: per-step loss compounds
quadratically over an action sequence \cite{dagger2011}, and selecting by
validation loss can miss much better policies \cite{mandlekar2021}.
Evaluation has therefore moved to closed-loop simulation, where the robot
repeatedly observes and acts \cite{simplerenv2024,libero2023}. Yet
per-frame state error remains a weak predictor of task success
(Sec.~\ref{sec:obs}). The controller target can also drift from the actual
end-effector position. In SimplerEnv's WidowX implementation, incremental
commands update the controller's internal target. Without controller-state
input, this gap reached 1.95~m in one failed diagnostic episode of an
earlier policy. The deployed system holds it to a few centimeters
(Fig.~\ref{fig:drift}). A policy unaware of this gap acts on a target the
arm has not reached.

MetricBridge is the first to make state explicit, so that each component
can be measured and replaced separately. Our approach follows a simple
observation: different manipulation tasks on the same arm use the same
controller dynamics. A dynamics prediction module learns this shared
response once, autonomously from positions, and uses it for every task.

We use this observation to build a common state interface. A frozen
embodied vision-language model \cite{embodiedr1_2025} provides features
from which a readout head estimates object and end-effector states in
physical units. The dynamics prediction module provides controller states
unavailable from images. Platforms with proprioception, such as LIBERO
\cite{libero2023}, supply it directly. One shared policy converts these
states into 8-step action chunks \cite{act2023} for three robot types.
All three use the same state format. Removing these inputs reduces task
success: on the Google Robot drawer-placement task, replacing the dynamics
prediction module with an analytic approximation reduces success from 97
to 2 of 108 episodes, even after retraining the policy for the new inputs.
Masking controller-state components on WidowX reduces success by 16.6
percentage points.

The system trains about 17M parameters, equal to 0.4\% of the backbone's
size, and uses 13k simulation demonstrations for the state policy. Under
official protocols, it reaches 77.8\% on WidowX, 83.7\% on Google Robot,
93.9\% on LIBERO, and 90.5\% on LIBERO-90. Replacing ground-truth object
poses with visual estimates reduces success by up to 10.1 percentage
points, depending on the suite.
On a real robot arm, initializing from simulation-trained weights raises
success from 57.6\% to 78.8\% compared with training from scratch across
five tasks (Sec.~\ref{sec:real}), bridging the sim-to-real gap and
generalizing to a task absent from simulation.

Our contributions are as follows.
\begin{itemize}
\setlength{\itemsep}{1pt}\setlength{\parsep}{0pt}\setlength{\topsep}{2pt}\setlength{\partopsep}{0pt}\setlength{\leftmargin}{1.2em}\setlength{\labelsep}{0.5em}
\item \textbf{The first metric state interface that connects a frozen embodied model to a shared state policy.} Each state component is explicit and
has physical units. We replace one component at a time with ground truth
and rerun the same episodes, without retraining, to identify which errors
reduce success. On WidowX, the loss from visual estimation is linked to
the grasped object's position and yaw, its rotation about the vertical
axis (Sec.~\ref{sec:q2}).
\item \textbf{Strong generalization through a policy that uses state in physical units.} The policy learns from physical state rather than scene
appearance. LIBERO-Plus tests it under changes to the robot's initial
state. Training only 0.4\% of the backbone's parameter count, the system
exceeds every entry in the official LIBERO-Plus \cite{liberoplus2026}
leaderboard snapshot without training on perturbed data (55.2\%, against
46.2\%). The simulation-trained weights also transfer to a real robot arm
(Sec.~\ref{sec:real}).
\item \textbf{A dynamics prediction module that provides controller states unavailable from images.} Controller response is specific to the arm and
shared across tasks. The module learns it autonomously from positions
once, without using evaluation episodes. At test time, it estimates
controller state from commands and images alone; the policy is shared
across arms. Replacing the module with an analytic approximation, even
after retraining the policy, reduces Google drawer-task success from 97
to 2 of 108 episodes (Sec.~\ref{sec:q2}). With the module, checkpoints
trained with the same setup reach 77.8\% on WidowX, the best among
simulator-trained methods without reinforcement learning or test-time
search (Sec.~\ref{sec:q1}).
\end{itemize}

\section{Related Work}
Vision-language-action models learn manipulation directly from observations
and instructions. These include transformer policies trained on large robot
datasets \cite{rt1_2022,gato2022,oxe2023,crossformer2024,hpt2024},
vision-language backbones that output action tokens
\cite{rt2_2023,openvla2024,octo2024,pi0fast2025,worldvla2025}, and diffusion
or flow heads that generate action sequences
\cite{diffusionpolicy2023,pi0_2024,rdt1b_2024,tbdvla2026,pi05_2025,gr00tn1_2025}.
As backbones grow, many methods train only small modules: parameter-efficient
fine-tuning \cite{openvla2024,lora2021}, action experts attached to a
pretrained backbone \cite{pi0_2024}, and recent extensions
\cite{lingbotvla2026,physbrain2026}. All use image, language, and
proprioception tokens as policy inputs. Physical state remains implicit,
without separate components to measure or replace. MetricBridge instead
uses a readout head to estimate object and end-effector states in physical
units from frozen features. A dynamics prediction module provides states
unavailable from images, and a shared policy uses the combined state. Each
state component can therefore be measured and replaced at test time.
RDT-1B \cite{rdt1b_2024} standardizes action units to combine data across
robots; we standardize the state inputs used during execution. Readout heads
on frozen models have been used to score failures \cite{farm2026} and
evaluate predictions \cite{frozenforecasting2025}; ours estimates metric
state for action selection.

A second line of work feeds state directly to the policy. Self-supervised
correspondence methods provide geometric state for policies that act from
visual input \cite{denseobjectnets2018,florence2019correspondence}, while
continuous rotation representations support pose prediction \cite{zhou6d}.
These methods use relative quantities and train the representation for the
task; we estimate state in physical units from a frozen model.
Privileged-teacher methods \cite{lbc2019,lee2020terrain,rma2021} train
with state information unavailable from images. Estimate, Don't Imitate
\cite{estimatedontimitate2025} trains a differentiable state-based teacher
and transfers its knowledge to a vision student through gradients. Our
teacher is not differentiable: the dynamics prediction module learns
controller dynamics autonomously from positions, and scripted teachers
with ground-truth state generate demonstrations. Our explicit state
interface connects this training information to visual inputs during
execution. SuperMimic \cite{supermimic2026} learns low-level dynamics from
recorded transitions in a differentiable world model that provides training
gradients. Our module runs during execution, providing state for one frozen
model and one shared policy across three robot types.

A third line of work studies factors affecting closed-loop success.
Benchmarks evaluate closed-loop behavior in simulation
\cite{simplerenv2024,libero2023,colosseum2024,robocasa2024}, while analyses
identify important choices in learning from offline demonstrations
\cite{mandlekar2021}. Related diagnostics correlate state-estimation error
with single-step grasping success \cite{burde2026}, or use counterfactual
analysis to link failures to action branches \cite{rescue2026}. IMPACT-VLA
\cite{impactvla2026} replaces entire input groups, such as wrist-camera
images or proprioception, in closed-loop LIBERO tests and measures success
for each combination. Our per-dimension ground-truth substitution replaces
one state component with its ground-truth value and reruns the official
protocol deterministically. This measures how individual state components
affect success, rather than entire input groups or action branches. On
WidowX, it links the performance loss from visual estimation to the grasped
object's position and yaw (Sec.~\ref{sec:q2}).

\section{Method}
Fig.~\ref{fig:system} shows the three parts of MetricBridge. A readout head
uses a frozen embodied vision-language model to estimate object states from
images. A dynamics prediction module for each robot supplies controller
states that cannot be determined from images. One shared policy uses the
combined state to predict 8-step action sequences for all three robots.

\subsection{Motivating Observations}
\label{sec:obs}

Two findings motivate our design (supplementary Table~S2,
Fig.~\ref{fig:drift}). First, lower offline state-estimation error does not
necessarily mean higher success during closed-loop control. We trained
readout heads on the same state-supervision data. On WidowX, the head with
lower median object-position error (2.10 versus 2.50~mm) succeeded in only
66 of 96 official episodes, compared with 80 for the other head. Selecting
by per-frame error would therefore choose the less successful head.
Second, the controller's target position can move far from the actual end
effector. Each motion command adds an increment to this internal target.
In one failed episode of an earlier policy without controller-state input,
the gripper stopped at the table, but continued commands moved the target
1.95~m below it (Fig.~\ref{fig:drift}, top). Our deployed policy uses the
controller target as input and keeps this distance to a few centimeters
in both successful and failed episodes re-recorded on the official layouts
(Fig.~\ref{fig:drift}, bottom). These distances are approximate: the official
layout defines the tool-center point (TCP) as the finger-link midpoint,
about 3~cm from the controller's TCP. The first finding motivates measuring
state errors and testing their effects one dimension at a time. The second
motivates a dynamics prediction module for state that images cannot reveal.

\subsection{Problem Setup}

\begin{figure*}[t]
\centering
\includegraphics[width=0.9\textwidth]{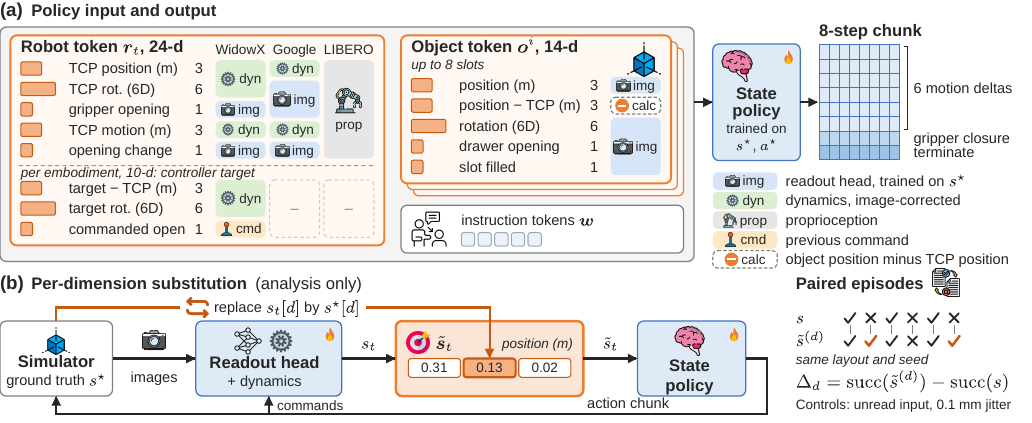}
\caption{Method details. (a)~Policy inputs and outputs: a 24-dimensional robot token, up to eight 14-dimensional object tokens, and an 8-step action sequence. Each state block is labeled with its source for each robot. (b)~Per-dimension substitution: we replace one estimated state dimension with its simulator value and compare each episode with the same episode run without replacement.}
\label{fig:detail}
\end{figure*}

At each control step, the policy receives a robot state
$r_t \in \mathbb{R}^{24}$ and up to eight object states $o^i_t \in
\mathbb{R}^{14}$, expressed in physical units
(Fig.~\ref{fig:detail}(a)). The robot state has 14 dimensions shared across
robot types and 10 reserved dimensions for robot-specific information.
The system uses only the inputs provided by the official interface: images,
robot sensor measurements (proprioception) when available, and a language
instruction represented as a token sequence. The policy predicts an
8-step sequence of 8-dimensional actions: six motion increments, a
gripper-closure command, and a termination flag. We train one policy,
$\pi_\theta\big(\hat{\bm{a}}_{t:t+7} \mid \bm{r}_t, \{\bm{o}^i_t\}, e, \bm{w}\big)$,
for all robots and benchmark suites, where $e$ identifies the robot type
and $\bm{w}$ contains the projected instruction tokens.

\subsection{Estimating the State}
The readout head maps the frozen model's features to explicit state values
in physical units and a world coordinate frame. The frozen backbone encodes
the image and instruction; cached instruction features also go to the policy.
The readout head (i) assigns one query to each entry in the robot's fixed
object vocabulary, (ii) uses cross-attention to estimate the end-effector
and object states, representing orientation with the 6D rotation form
\cite{zhou6d}, and (iii) uses a linear presence head to predict which objects
are in the scene. Predictions from the first frame determine which object
slots are filled. The head also learns to locate objects in 2D images (grounding), using
the base model's released dataset as auxiliary supervision.\footnote{Real-image frames with
2D point labels only.}

The dynamics prediction module estimates controller state that images alone
cannot reveal. It learns each arm's controller dynamics autonomously from
training positions, once per arm, without using evaluation episodes. During
execution, it estimates controller state from commands and images. In LIBERO,
robot sensor measurements are available directly.

\subsection{The Shared Policy}
The policy is a small transformer that takes state and instruction tokens
as input. We project cached instruction features into its token space and
use a learned query to attend to them. This preserves distinctions between
instructions that become nearly identical when their tokens are pooled into
one vector. Robot and object states provide the remaining input tokens.
A small refinement head (refiner) uses the frozen features to update the WidowX
end-effector estimate between planning steps. One output head predicts the
action sequence for all robot types. The system has 17.2M trainable
parameters, about 0.4\% of the backbone (supplementary Table~S4).

\subsection{Training}
We train the components separately in the order shown in
Fig.~\ref{fig:system}, without passing gradients between them
(supplementary Table~S3). The policy minimizes
\begin{equation}
\mathcal{L}(\theta) = \mathcal{L}_{\mathrm{mo}}
+ \lambda_{\mathrm{cl}}\,\mathcal{L}_{\mathrm{cl}}
+ \lambda_{\mathrm{te}}\,\mathcal{L}_{\mathrm{te}},
\label{eq:losstotal}
\end{equation}
\begin{equation}
\mathcal{L}_{\mathrm{mo}} =
\frac{\sum_{t,h,d} m_{t,h,d}\,
\rho_\delta\big(\hat{a}_{t,h,d} - a_{t,h,d}\big)}
{\sum_{t,h,d} m_{t,h,d}},
\label{eq:lossmo}
\end{equation}
\begin{equation}
\begin{split}
\mathcal{L}_{\bullet} ={}& -\frac{1}{\sum_{t,h} u_{t,h}}
\sum_{t,h} u_{t,h}\Big[y^{\bullet}_{t,h}\log\hat{y}^{\bullet}_{t,h}\\
&+ \big(1-y^{\bullet}_{t,h}\big)\log\big(1-\hat{y}^{\bullet}_{t,h}\big)\Big],
\quad \bullet \in \{\mathrm{cl},\mathrm{te}\},
\end{split}
\label{eq:lossbce}
\end{equation}
where $\rho_\delta$ is the Huber loss ($\delta = 0.2$, actions scaled to
$[-1,1]$), $v_{t,h}$ marks the valid steps of a chunk, and $m_{t,h,d} =
v_{t,h}\cdot\mathbf{1}[d \in \mathcal{A}_e]$ restricts the motion term to
the active dimensions of embodiment $e$. In Eq.~\eqref{eq:lossbce},
$y^{\mathrm{cl}}_{t,h}$ is the gripper-closure label with $u_{t,h}=v_{t,h}$,
and $y^{\mathrm{te}}_{t,h}$ is the termination label. For termination,
$u_{t,h}$ gives greater weight to positive labels: failing to stop can cause
an episode to fail when the policy's flag determines when execution ends.

\subsection{Per-dimension Substitution}
Per-dimension substitution tests how an error in one state variable affects
closed-loop task success. We replace that variable with its true value while
leaving the other state variables unchanged: a single-variable
\emph{do-intervention} in causal inference \cite{pearl2009}. For estimated
state $s_t$ and ground truth $s^{\star}_t$, replacing dimension $d$ gives
(Fig.~\ref{fig:detail}(b)):
\begin{equation}
\tilde{s}_t[j] = s^{\star}_t[j] \;\text{if}\; j = d,
\quad s_t[j] \;\text{otherwise},
\label{eq:subst}
\end{equation}
All other inputs and random seeds are held fixed. Because closed-loop
execution is deterministic, each episode can be compared exactly with the
same episode run without replacement. We measure the effect as the net
change in success over these paired runs,
$\Delta_d =
\mathrm{succ}(\tilde{s}^{(d)}) - \mathrm{succ}(s)$, after replacing dimension
$d$ with its true value. We interpret this change using the negative and
placebo controls in Sec.~\ref{sec:q2}. This analysis requires ground truth
and is therefore conducted in simulation.

\section{Experiments}
We evaluate five questions. (Q1) How well do checkpoints trained with the same
setup perform under official protocols? (Q2) How does each source of state
information affect success, and which visual estimates cause failures?
(Q3) Which design choices matter for the small state policy? (Q4) Does
training in simulation improve performance on a real robot? (Q5) Which
settings do these results cover?

\begin{table*}[t]
\centering
\caption{Success rates (\%) on the official benchmarks. Our vision-level results are averaged over three seeds; comparison results are reported by prior work or re-run by us.}
\label{tab:main}
\footnotesize
\setlength{\tabcolsep}{5pt}
\begin{tabular}{lcccccc}
\toprule
Method & Params & WidowX & VM & VA & LIBERO & L-90 \\
\midrule
MetricBridge & 17M & \textbf{77.8} & 83.7 & 75.9 &
93.9 & 90.5 \\
MetricBridge, MSE loss (control) & 17M & 78.5 & 83.3 &
76.4 & 93.2 & 89.9 \\
MetricBridge, latent & 15M & 6.2 & 21.1 &
17.8 & 27.9 & 26.0 \\
\midrule
TBD-VLA \cite{tbdvla2026} & 2B & 66.8 & 91.0 & -- & -- & -- \\
PhysBrain \cite{physbrain2026} & 8B & 77.6 & 91.3 & -- & -- & -- \\
Xiaomi-Robotics-0 \cite{xiaomi2026} & 4.7B & 75.2 & 85.5 &
74.7 & -- & -- \\
Embodied-R1.5-VLA \cite{embodiedr15_2026} & 8B & 74.0 &
92.4 & 71.5 & -- & -- \\
SpatialVLA \cite{spatialvla2025} & 3.5B & 42.7 & 75.1 & 70.7 & 78.1 & -- \\
InternVLA-M1 \cite{internvlam1_2025} & 4.1B & 71.7 & 80.7 & 76.0 & 95.9 & -- \\
MemoryVLA \cite{memoryvla2025} & 7B & 71.9 & 77.7 & 67.7 & 96.7 & 95.6 \\
QueST \cite{quest2024,riptvla2025} & 20M & -- & -- & -- & 82.7 & 88.6 \\
\bottomrule
\end{tabular}
\end{table*}

\begin{figure*}[t]
\centering
\includegraphics[width=0.9\textwidth]{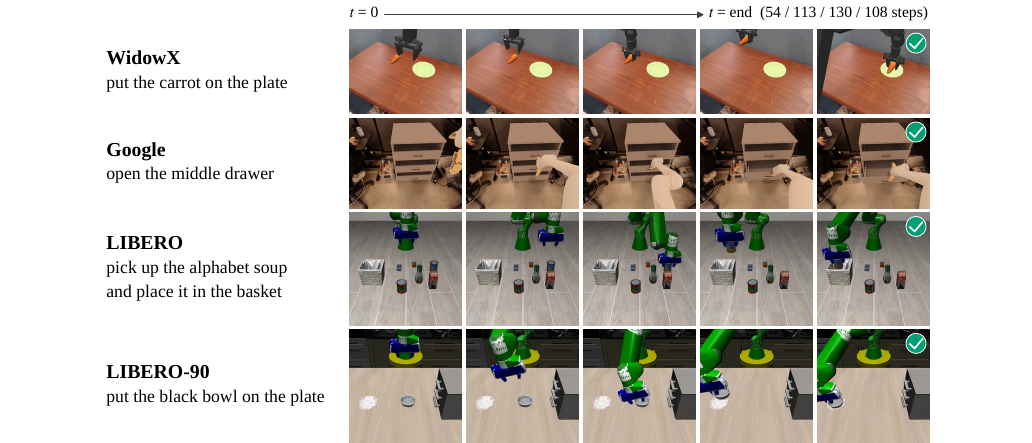}
\caption{Successful task executions by the deployed vision-level system, one row per suite, re-recorded on the official layouts.}
\label{fig:rollouts}
\end{figure*}

\subsection{Experimental Setup}
\label{sec:setup}
\textbf{Benchmarks.} We evaluate the same trained components on four
benchmark suites. In SimplerEnv \cite{simplerenv2024}, WidowX has three
scenes with 96 official episodes per seed, and Google Robot has Visual
Matching (864 episodes) and Variant Aggregation (1722 episodes). LIBERO
\cite{libero2023} has four suites of 500 episodes with newly sampled layouts
checked for collisions. LIBERO-90 has 4500 episodes and a 400-step limit.
The other suites use their official step limits.

\textbf{Data.} The demonstration sources differ by suite. For WidowX and
Google, we generate demonstrations using scripted teachers with access to
simulator state. LIBERO and LIBERO-90 use the official human demonstrations.
Training layouts never overlap the official evaluation layouts. WidowX and
Google training positions are sampled outside circles centered on every
official object position, with radii of at least 50 mm on WidowX (15 mm for
eggplant, whose placement region is small) and 30--40 mm on Google.

\textbf{Metrics and input settings.} We report success rates over complete
episodes. The predicted terminate flag is recorded but does not change the
environment's final-step success criterion. Official results average three
training seeds; each checkpoint is evaluated once on the fixed official
episodes, which are never used to select checkpoints. We compare three
input settings. \emph{State-level} uses ground-truth object poses and
controller states from the dynamics prediction module or proprioception;
it is a reference for analysis, not a deployable system. \emph{Vision-level}
uses the deployed interface with visual state estimates and the available
commands and proprioception. \emph{Masked} removes the controller-supplied
dimensions. Results from other papers use their respective training data.

\subsection{Main Results}
\label{sec:q1}

A single frozen backbone and one shared policy serve all four suites.
Under official protocols, the vision-level system reaches 77.8\% on WidowX,
83.7\% on Google Visual Matching, and 93.9\% on LIBERO
(Table~\ref{tab:main}) (Q1). Fig.~\ref{fig:rollouts} shows one task execution
per suite. Detailed results are in supplementary Table~S1: LIBERO object
placement and spatial-relation tasks approach perfect success, while
libero\_10 and goal tasks have lower success; eggplant is the hardest WidowX
task. On WidowX, 77.8\% is state of the art among simulator-trained methods
without reinforcement learning or test-time search
(Table~\ref{tab:inclass}). Google results average four tasks (three-task
means: 83.3\% and 75.8\%). All our results use checkpoints trained with the same setup,
without suite-specific fine-tuning. Comparison results come from public
reports; these methods do not train on simulator-generated teacher
demonstrations, and several train two orders of magnitude more parameters.

\begin{table}[t]
\centering
\caption{WidowX success (\%) of simulator-trained methods without reinforcement learning or test-time search. Results are as reported by each paper.}
\label{tab:inclass}
\small
\begin{tabular}{lc}
\toprule
Method & WidowX \\
\midrule
MetricBridge (ours; simulator demos) & \textbf{77.8} \\
MVP-LAM \cite{mvplam2026}; 100 sim rollouts & 60.4 \\
ConLA \cite{conla2026}; 100 sim rollouts & 60.4 \\
LAPA \cite{lapa2024}; 100 sim rollouts & 57.3 \\
\bottomrule
\end{tabular}
\end{table}

\subsection{How State Information Affects Success}
\label{sec:q2}
\textbf{Control experiments.} Two controls test changes that provide no
new information to the policy. Replacing the target object's yaw with its
true value changes no episode outcomes because the policy does not use
this input (negative control \cite{lipsitch2010}). Adding 0.1~mm random
noise to estimated object positions changes some successes to failures and
some failures to successes, but leaves the total nearly unchanged (placebo
control).

\textbf{State input comparison.} We compare the input settings on matched
episodes from our development suites (Table~\ref{tab:ablation}) (Q2).
Replacing ground-truth object poses with visual estimates reduces success
by 10.1 percentage points on WidowX and 2--3 on Google and LIBERO. Removing
controller-supplied dimensions causes a further drop of 2.8 points on Google
and 16.6 on WidowX. Success drops sharply on LIBERO and LIBERO-90, where
robot state must then be estimated by the readout head.

\textbf{Per-dimension substitution.} Replacing visual estimates with ground
truth identifies the grasped object's pose as the source of the
vision-level performance gap (Table~\ref{tab:substitution}). Correcting its
position or yaw recovers a large share of the lost success, while correcting
the target object's position does not. Correcting both object poses recovers
63 of the 88 episodes lost with visual estimates. Replacing the dynamics
prediction module with an analytic approximation reduces Google drawer
success from 97 to 2 of 108 episodes, even after retraining the policy for
the changed inputs.

\begin{figure}[t]
\centering
\includegraphics[width=0.9\linewidth]{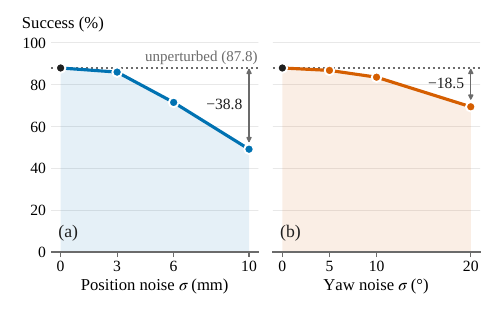}
\caption{Success of the state-level system on WidowX after adding Gaussian noise to object (a)~positions and (b)~yaw angles.}
\label{fig:tolerance}
\end{figure}

\textbf{Tolerance to state errors.} We add Gaussian noise to ground-truth
object states: a fixed bias per episode plus random noise at each query
(Fig.~\ref{fig:tolerance}). The two error types have different effects.
Yaw noise up to 10$^\circ$ reduces success by 1--4 percentage points, whereas
6 mm of position noise reduces it by 16 points. Success therefore depends
on how much error each state dimension can tolerate, not just the mean error.

\begin{table}[t]
\centering
\caption{Replacing estimated state dimensions with ground truth on WidowX (vision-level, 864 episodes). The control adds 0.1~mm random noise to estimated object positions.}
\label{tab:substitution}
\begin{tabular}{lcc}
\toprule
Substituted dimension & Success (\%) & Net episodes \\
\midrule
None (baseline)   & 77.7 & -- \\
Control, 0.1~mm jitter & 77.8 & $+1$ \\
\midrule
Grasped-object position & 81.5 & $+33$ \\
Target-object position  & 76.4 & $-11$ \\
Object position (both)  & 81.6 & $+34$ \\
Grasped-object yaw      & 82.2 & $+39$ \\
Both object poses       & 85.0 & $+63$ \\
\bottomrule
\end{tabular}
\end{table}

\subsection{Zero-Shot Robustness to Initial-State Changes}
\label{sec:lp}
Without training on perturbed data, the system scores 55.2\% on changes
to robot initial states, exceeding the strongest entry in the official
leaderboard snapshot at 46.2\% (Table~\ref{tab:liberoplus}). On matched
episodes without perturbations, the same evaluation procedure gives 97.5\%,
so the drop reflects the perturbations rather than the procedure. The gain
is not due to different training data: the strongest leaderboard entry uses
the same standard demonstrations, and the entry trained on this benchmark's
perturbation data scores lower (Table~\ref{tab:liberoplus}). Success decreases
gradually across the five difficulty levels, from 79.4\% at level 1 to
33.0\% at level 5. Every failed run reaches the step limit without completing
the task, rather than aborting.

\begin{table}[t]
\centering
\caption{Zero-shot success (\%) on LIBERO-Plus robot-initial-state changes. Official benchmark rows come from the leaderboard snapshot; bottom rows are results reported by other papers.}
\label{tab:liberoplus}
\setlength{\tabcolsep}{4pt}
\small
\begin{tabular}{lcc}
\toprule
Method & Params & Robot \\
\midrule
MetricBridge (ours) & 17M$^{f}$ & \textbf{55.2} \\
\midrule
\multicolumn{3}{l}{\emph{Official benchmark (leaderboard snapshot)}} \\
UniVLA \cite{univla2026} & 7B & 46.2 \\
NORA \cite{nora2025} & 3B & 37.0 \\
OpenVLA-OFT+ \cite{openvlaoft2025} & 7B & 30.3 \\
$\pi_0$ \cite{pi0_2024} & 3.3B & 6.0 \\
OpenVLA \cite{openvla2024} & 7B & 3.5 \\
\midrule
\multicolumn{3}{l}{\emph{Results reported by other papers}} \\
SRPO (augm.\ + online RL) \cite{srpo2026} & 7B & 62.0 \\
TBD-VLA \cite{tbdvla2026} & 2B & 60.4 \\
InternVLA-A1.5 \cite{internvlaa15_2026} & 2.5B & 55.1 \\
\bottomrule
\end{tabular}

\vspace{2pt}
\raggedright\footnotesize $^{f}$ frozen 4B backbone. We train 17M
parameters and still run the full backbone at deployment.
Only changes to robot initial states are evaluated.
\end{table}

\begin{table}[b]
\centering
\caption{Results on our development suites (three-seed means, \%): state input settings (Q2), followed by component comparisons using state-level inputs (Q3).}
\label{tab:ablation}

\setlength{\tabcolsep}{4pt}
\resizebox{\columnwidth}{!}{%
\begin{tabular}{lcccc}
\toprule
Variant & WidowX & Google & LIBERO & L-90 \\
\midrule
State-level (reference)          & 87.8 & 93.8 & 95.2 & 87.9 \\
Vision-level (deployed)          & 77.7 & 91.7 & 92.3 & 88.5 \\
Masked controller dims           & 61.1 & 88.9 & 24.7 & 13.5 \\
\midrule
Equal embodiment weights         & 74.9 & 95.1 & 94.0 & 88.2 \\
Per-embodiment heads             & 87.4 & 93.5 & 95.2 & 88.4 \\
WidowX-only policy               & 91.1 & -- & -- & -- \\
Google-only policy               & -- & 97.5 & -- & -- \\
LIBERO-only policy               & -- & -- & 93.5 & 87.0 \\
\bottomrule
\end{tabular}}
\end{table}

\begin{figure*}[t]
\centering
\includegraphics[width=0.75\textwidth]{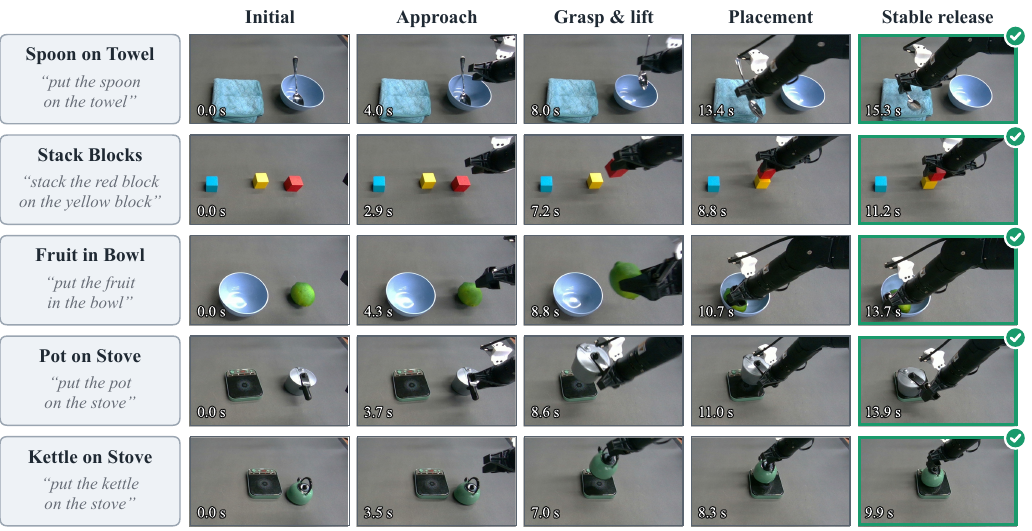}
\caption{Real-robot task executions, one successful episode per task from the initial scene to stable object release (fixed camera; time in seconds).}
\label{fig:realrollouts}
\end{figure*}

\subsection{Ablation Studies}
\label{sec:q3}
Explicit state inputs are essential for the small policy. In the latent
control, nine learned queries replace these inputs; the decoder, policy
transformer, data, and loss stay the same, with end-to-end training. Success
falls to 6.2\% on WidowX, 21.1\% and 17.8\% on Google, and 27.9\% and 26.0\%
on LIBERO and LIBERO-90 (Table~\ref{tab:main}, \emph{latent}). Adding the
deployed system's robot state on WidowX and Google does not close the gap
(supplementary material).
Output-head design has little effect: separate heads for each robot stay
within half a percentage point of the shared head on every suite. Training
weights across robots matter more: equal weights reduce WidowX success by
12.9 points, with little effect elsewhere. Joint training does not clearly
reduce success compared with separate policies for each robot. Separate
policies score higher on WidowX and Google, within the variation among
three checkpoints, while the joint policy scores higher on LIBERO.
We also compare the chosen loss with mean squared error (MSE). This choice
was made after evaluating one official LIBERO seed, but the two loss
families stay within one point on every suite across three official
seeds (Table~\ref{tab:main}); the results depend little on this choice.
Five other changes did not improve success: a generative flow-matching
action head (worse than the deployed head for the WidowX policy; the scripted
teacher gives one command per state, leaving no alternative commands for
sampling to capture), training outputs to match a larger head, adding noise
to inputs, smoothing state inputs with a low-pass filter, and longer training.

\begin{figure}[t]
\centering
\includegraphics[width=0.9\columnwidth]{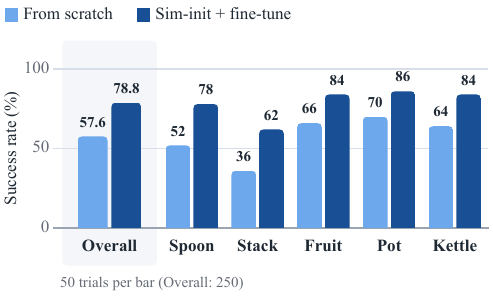}
\caption{Real-robot success after training from scratch or starting from simulation-trained weights (Sim-init + fine-tune).}
\label{fig:realsuccess}
\end{figure}

\subsection{Real-Robot Transfer}
\label{sec:real}

\textbf{Setup.} We use a robot arm with one fixed camera and one wrist
camera, both at 1280$\times$720 and 30~fps. Each of the five tasks has 60
demonstrations (Fig.~\ref{fig:realrollouts}). Four tasks are based on the three
simulation environments (Sec.~\ref{sec:setup}); fruit in bowl is absent from
simulation. One policy is trained on all five tasks. We compare
\emph{From scratch} with \emph{Sim-init + fine-tune}, which starts from
simulation-trained weights. Both use the same demonstrations and number of
training steps, and are tested under identical conditions with 50 trials
per task (250 per method).

\textbf{Results.} Starting from simulation-trained weights improves
real-robot success on all five tasks (Fig.~\ref{fig:realsuccess}) (Q4). The
overall gain is about five times its standard error, with the largest gains
on spoon and stack, the hardest tasks to learn from scratch. Both methods
use the same demonstrations, training steps, and evaluation, so the gain
measures the benefit of simulation training. MetricBridge bridges the
sim-to-real gap and generalizes across tasks, including fruit in bowl,
which is absent from simulation.

\subsection{Scope of the Results}
\label{sec:q4}
Three conditions define the scope of these results. First, training data
differ by suite: WidowX and Google use scripted teachers with access to
simulator state, while LIBERO uses official human demonstrations. Methods
in Table~\ref{tab:main} are compared within each suite and protocol. Second,
official episodes are not used to select checkpoints. Design decisions use
our development suites and checks, except for the disclosed loss comparison
(Sec.~\ref{sec:q3}). Official evaluation is run once per configuration family, and
training layouts never overlap official evaluation layouts
(Sec.~\ref{sec:setup}). Third, the state-replacement analysis requires true state values, so
we report it only in simulation.
The LIBERO-Plus test (Sec.~\ref{sec:lp}) covers one of seven perturbation
types, with one trial per instance. Real-robot experiments cover five tasks
on one arm, with 50 trials per task and training method.

\section{Conclusion}
MetricBridge is the first metric state interface between a frozen embodied
model and a shared state policy. A lightweight readout and a dynamics
prediction module provide explicit states in physical units, so each
dimension can be measured and replaced at test time. End-to-end VLAs leave
these states implicit, preventing this direct analysis. Replacing estimated
dimensions with ground truth links the remaining vision-level performance
gap to the grasped object's pose. The same design works across platforms:
without training on perturbed data, it exceeds the highest official
LIBERO-Plus leaderboard score, and simulation-trained weights transfer to
a real robot arm. Including this interface in VLA pretraining could help
one model adapt to robots with different control interfaces.

{
    \small
    \bibliographystyle{ieeenat_fullname}
    \bibliography{references}

\begin{thebibliography}{59}
\providecommand{\natexlab}[1]{#1}
\providecommand{\url}[1]{\texttt{#1}}
\expandafter\ifx\csname urlstyle\endcsname\relax
  \providecommand{\doi}[1]{doi: #1}\else
  \providecommand{\doi}{doi: \begingroup \urlstyle{rm}\Url}\fi

\bibitem[Ahmedt-Aristizabal et~al.(2026)Ahmedt-Aristizabal, Khamis, Armin, and
  Petersson]{rescue2026}
David Ahmedt-Aristizabal, Abdelwahed Khamis, Mohammad~Ali Armin, and Lars
  Petersson.
\newblock {RESCUE}: Is this alarm worth acting on? counterfactual evaluation of
  {VLA} runtime monitors.
\newblock arXiv preprint arXiv:2610.13516, 2026.

\bibitem[Alder(2002)]{alder2002}
Ken Alder.
\newblock \emph{The Measure of All Things: The Seven-Year Odyssey and Hidden
  Error That Transformed the World}.
\newblock Free Press, New York, 2002.

\bibitem[Black et~al.(2025)Black, Brown, Driess, Esmail, et~al.]{pi0_2024}
Kevin Black, Noah Brown, Danny Driess, Adnan Esmail, et~al.
\newblock $\pi_0$: A vision-language-action flow model for general robot
  control.
\newblock In \emph{Robotics: Science and Systems ({RSS})}, 2025.

\bibitem[Brohan et~al.(2022)Brohan, Brown, Carbajal, et~al.]{rt1_2022}
Anthony Brohan, Noah Brown, Justice Carbajal, et~al.
\newblock {RT-1}: Robotics transformer for real-world control at scale.
\newblock arXiv preprint arXiv:2212.06817, 2022.

\bibitem[Brohan et~al.(2023)Brohan, Brown, Carbajal, et~al.]{rt2_2023}
Anthony Brohan, Noah Brown, Justice Carbajal, et~al.
\newblock {RT-2}: Vision-language-action models transfer web knowledge to
  robotic control.
\newblock arXiv preprint arXiv:2307.15818, 2023.

\bibitem[Bu et~al.(2025)Bu, Yang, Cai, Gao, Ren, Yao, Luo, and Li]{univla2026}
Qingwen Bu, Yanting Yang, Jisong Cai, Shenyuan Gao, Guanghui Ren, Maoqing Yao,
  Ping Luo, and Hongyang Li.
\newblock {UniVLA}: Learning to act anywhere with task-centric latent actions.
\newblock In \emph{Robotics: Science and Systems ({RSS})}, 2025.

\bibitem[Burde et~al.(2026)Burde, Burget, and Sattler]{burde2026}
Varun Burde, Pavel Burget, and Torsten Sattler.
\newblock Benchmarking the effects of object pose estimation and reconstruction
  on robotic grasping success.
\newblock arXiv preprint arXiv:2602.17101, 2026.

\bibitem[Cai et~al.(2026)Cai, Guo, He, et~al.]{xiaomi2026}
Rui Cai, Jun Guo, Xinze He, et~al.
\newblock {Xiaomi-Robotics-0}: An open-sourced vision-language-action model
  with real-time execution.
\newblock arXiv preprint arXiv:2602.12684, 2026.

\bibitem[Cen et~al.(2025)Cen, Yu, Yuan, et~al.]{worldvla2025}
Jun Cen, Chaohui Yu, Hangjie Yuan, et~al.
\newblock {WorldVLA}: Towards autoregressive action world model.
\newblock arXiv preprint arXiv:2506.21539, 2025.

\bibitem[Chen et~al.(2019)Chen, Zhou, Koltun, and Kr{\"a}henb{\"u}hl]{lbc2019}
Dian Chen, Brady Zhou, Vladlen Koltun, and Philipp Kr{\"a}henb{\"u}hl.
\newblock Learning by cheating.
\newblock In \emph{Conference on Robot Learning ({CoRL})}, 2019.

\bibitem[Chen et~al.(2025)Chen, Chen, Fu, et~al.]{internvlam1_2025}
Xinyi Chen, Yilun Chen, Yanwei Fu, et~al.
\newblock {InternVLA-M1}: A spatially guided vision-language-action framework
  for generalist robot policy.
\newblock arXiv preprint arXiv:2510.13778, 2025.

\bibitem[Chi et~al.(2023)Chi, Xu, Feng, et~al.]{diffusionpolicy2023}
Cheng Chi, Zhenjia Xu, Siyuan Feng, et~al.
\newblock Diffusion policy: Visuomotor policy learning via action diffusion.
\newblock In \emph{Robotics: Science and Systems ({RSS})}, 2023.

\bibitem[Dai et~al.(2026)Dai, Lan, Zhou, Zhao, Su, Tong, Guan, and
  Yang]{conla2026}
Weisheng Dai, Kai Lan, Jianyi Zhou, Bo Zhao, Xiu Su, Junwen Tong, Weili Guan,
  and Shuo Yang.
\newblock {ConLA}: Contrastive latent action learning from human videos for
  robotic manipulation.
\newblock arXiv:2602.00557, 2026.

\bibitem[Doshi et~al.(2024)Doshi, Walke, Mees, et~al.]{crossformer2024}
Ria Doshi, Homer Walke, Oier Mees, et~al.
\newblock Scaling cross-embodied learning: One policy for manipulation,
  navigation, locomotion and aviation.
\newblock In \emph{Conference on Robot Learning ({CoRL})}, 2024.

\bibitem[Fei et~al.(2025{\natexlab{a}})Fei, Wang, Ji, et~al.]{srpo2026}
Senyu Fei, Siyin Wang, Li Ji, et~al.
\newblock {SRPO}: Self-referential policy optimization for
  vision-language-action models.
\newblock arXiv preprint arXiv:2511.15605, 2025{\natexlab{a}}.

\bibitem[Fei et~al.(2025{\natexlab{b}})Fei, Wang, Shi, Dai, Cai, Qian, Ji, He,
  Zhang, Fei, Fu, Gong, and Qiu]{liberoplus2026}
Senyu Fei, Siyin Wang, Junhao Shi, Zihao Dai, Jikun Cai, Pengfang Qian, Li Ji,
  Xinzhe He, Shiduo Zhang, Zhaoye Fei, Jinlan Fu, Jingjing Gong, and Xipeng
  Qiu.
\newblock Libero-plus: In-depth robustness analysis of vision-language-action
  models, 2025{\natexlab{b}}.
\newblock CVPR 2026.

\bibitem[Florence et~al.(2020)Florence, Manuelli, and
  Tedrake]{florence2019correspondence}
Pete Florence, Lucas Manuelli, and Russ Tedrake.
\newblock Self-supervised correspondence in visuomotor policy learning.
\newblock \emph{IEEE Robotics and Automation Letters}, 2020.
\newblock arXiv:1909.06933.

\bibitem[Florence et~al.(2018)Florence, Manuelli, and
  Tedrake]{denseobjectnets2018}
Peter~R. Florence, Lucas Manuelli, and Russ Tedrake.
\newblock Dense object nets: Learning dense visual object descriptors by and
  for robotic manipulation.
\newblock In \emph{Conference on Robot Learning ({CoRL})}, 2018.

\bibitem[Hu et~al.(2022)Hu, Shen, Wallis, et~al.]{lora2021}
Edward~J. Hu, Yelong Shen, Phillip Wallis, et~al.
\newblock {LoRA}: Low-rank adaptation of large language models.
\newblock In \emph{International Conference on Learning Representations
  ({ICLR})}, 2022.

\bibitem[Hung et~al.(2025)Hung, Sun, Hong, et~al.]{nora2025}
Chia-Yu Hung, Qi Sun, Pengfei Hong, et~al.
\newblock {NORA}: A small open-sourced generalist vision language action model
  for embodied tasks.
\newblock arXiv preprint arXiv:2504.19854, 2025.

\bibitem[Kim and Park(2026)]{impactvla2026}
Jinwoong Kim and Sangjin Park.
\newblock {IMPACT-VLA}: Interaction-aware multimodal propagation attribution
  via counterfactual trajectories for vision-language-action policies.
\newblock arXiv preprint arXiv:2609.15005, 2026.

\bibitem[Kim et~al.(2024)Kim, Pertsch, Karamcheti, et~al.]{openvla2024}
Moo~Jin Kim, Karl Pertsch, Siddharth Karamcheti, et~al.
\newblock {OpenVLA}: An open-source vision-language-action model.
\newblock In \emph{Conference on Robot Learning ({CoRL})}, pages 2679--2713,
  2024.

\bibitem[Kim et~al.(2025)Kim, Finn, and Liang]{openvlaoft2025}
Moo~Jin Kim, Chelsea Finn, and Percy Liang.
\newblock Fine-tuning vision-language-action models: Optimizing speed and
  success.
\newblock In \emph{Robotics: Science and Systems ({RSS})}, 2025.

\bibitem[Kumar et~al.(2021)Kumar, Fu, Pathak, and Malik]{rma2021}
Ashish Kumar, Zipeng Fu, Deepak Pathak, and Jitendra Malik.
\newblock {RMA}: Rapid motor adaptation for legged robots.
\newblock In \emph{Robotics: Science and Systems ({RSS})}, 2021.

\bibitem[Lee et~al.(2020)Lee, Hwangbo, Wellhausen, et~al.]{lee2020terrain}
Joonho Lee, Jemin Hwangbo, Lorenz Wellhausen, et~al.
\newblock Learning quadrupedal locomotion over challenging terrain.
\newblock \emph{Science Robotics}, 5\penalty0 (47):\penalty0 eabc5986, 2020.

\bibitem[Lee et~al.(2026{\natexlab{a}})Lee, Lee, Ju, Cho, Koo, Zhao, Hong, and
  Lee]{mvplam2026}
Jung~Min Lee, Dohyeok Lee, Seokhun Ju, Taehyun Cho, Jin~Woo Koo, Li Zhao,
  Sangwoo Hong, and Jungwoo Lee.
\newblock {MVP-LAM}: Learning action-centric latent action via cross-viewpoint
  reconstruction.
\newblock arXiv:2602.03668, 2026{\natexlab{a}}.

\bibitem[Lee et~al.(2026{\natexlab{b}})Lee, Kang, and Kuo]{tbdvla2026}
Sung-Wook Lee, Xuhui Kang, and Yen-Ling Kuo.
\newblock {TBD-VLA}: Temporal block diffusion vision language action model.
\newblock In \emph{Conference on Robot Learning ({CoRL})}, 2026{\natexlab{b}}.
\newblock Poster; arXiv:2606.07895.

\bibitem[Li et~al.(2024)Li, Hsu, Gu, et~al.]{simplerenv2024}
Xuanlin Li, Kyle Hsu, Jiayuan Gu, et~al.
\newblock Evaluating real-world robot manipulation policies in simulation.
\newblock arXiv preprint arXiv:2405.05941, 2024.
\newblock {SimplerEnv} benchmark.

\bibitem[Lian et~al.(2026)Lian, Yu, Lin, et~al.]{physbrain2026}
Shijie Lian, Bin Yu, Xiaopeng Lin, et~al.
\newblock {PhysBrain} 1.0 technical report.
\newblock arXiv preprint arXiv:2605.15298, 2026.

\bibitem[Liao et~al.(2026)Liao, Shao, Long, Zakka, Horowitz, Abbeel, and
  Sreenath]{supermimic2026}
Qiayuan Liao, Yiyang Shao, Junfeng Long, Kevin Zakka, Roberto Horowitz, Pieter
  Abbeel, and Koushil Sreenath.
\newblock Supermimic: Scaling humanoid whole-body control with one
  differentiable world model, 2026.
\newblock {CoRL} 2026; concurrent work.

\bibitem[Lipsitch et~al.(2010)Lipsitch, Tchetgen~Tchetgen, and
  Cohen]{lipsitch2010}
Marc Lipsitch, Eric Tchetgen~Tchetgen, and Ted Cohen.
\newblock Negative controls: A tool for detecting confounding and bias in
  observational studies.
\newblock \emph{Epidemiology}, 21\penalty0 (3):\penalty0 383--388, 2010.

\bibitem[Liu et~al.(2023)Liu, Zhu, Gao, Feng, Liu, Zhu, and Stone]{libero2023}
Bo Liu, Yifeng Zhu, Chongkai Gao, Yihao Feng, Qiang Liu, Yuke Zhu, and Peter
  Stone.
\newblock {LIBERO}: Benchmarking knowledge transfer for lifelong robot
  learning, 2023.
\newblock {NeurIPS} 2023 Datasets and Benchmarks.

\bibitem[Liu et~al.(2024)Liu, Wu, Li, et~al.]{rdt1b_2024}
Songming Liu, Lingxuan Wu, Bangguo Li, et~al.
\newblock {RDT-1B}: A diffusion foundation model for bimanual manipulation,
  2024.
\newblock {ICLR} 2025.

\bibitem[Ma et~al.(2026)Ma, Cai, Xu, et~al.]{internvlaa15_2026}
Haoxiang Ma, Junhao Cai, Xiaoxu Xu, et~al.
\newblock {InternVLA-A1.5}: Unifying understanding, latent foresight, and
  action for compositional generalization.
\newblock arXiv preprint arXiv:2607.04988, 2026.

\bibitem[Mandlekar et~al.(2021)Mandlekar, Xu, Wong, et~al.]{mandlekar2021}
Ajay Mandlekar, Danfei Xu, Josiah Wong, et~al.
\newblock What matters in learning from offline human demonstrations for robot
  manipulation, 2021.
\newblock {CoRL} 2021.

\bibitem[Mete et~al.(2024)Mete, Xue, Wilcox, Chen, and Garg]{quest2024}
Atharva Mete, Haotian Xue, Albert Wilcox, Yongxin Chen, and Animesh Garg.
\newblock {QueST}: Self-supervised skill abstractions for learning continuous
  control.
\newblock In \emph{Advances in Neural Information Processing Systems
  ({NeurIPS})}, 2024.

\bibitem[Nasiriany et~al.(2024)Nasiriany, Maddukuri, Zhang,
  et~al.]{robocasa2024}
Soroush Nasiriany, Abhiram Maddukuri, Lance Zhang, et~al.
\newblock {RoboCasa}: Large-scale simulation of everyday tasks for generalist
  robots.
\newblock arXiv preprint arXiv:2406.02523, 2024.

\bibitem[{NVIDIA} et~al.(2025)]{gr00tn1_2025}
{NVIDIA} et~al.
\newblock {GR00T N1}: An open foundation model for generalist humanoid robots.
\newblock arXiv preprint arXiv:2503.14734, 2025.

\bibitem[{Octo Model Team} et~al.(2024){Octo Model Team}, Ghosh, Walke,
  et~al.]{octo2024}
{Octo Model Team}, Dibya Ghosh, Homer Walke, et~al.
\newblock Octo: An open-source generalist robot policy.
\newblock arXiv preprint arXiv:2405.12213, 2024.

\bibitem[{Open X-Embodiment Collaboration} et~al.(2024)]{oxe2023}
{Open X-Embodiment Collaboration} et~al.
\newblock Open {X-Embodiment}: Robotic learning datasets and {RT-X} models.
\newblock In \emph{IEEE International Conference on Robotics and Automation
  ({ICRA})}, pages 6892--6903, 2024.

\bibitem[Pearl(2009)]{pearl2009}
Judea Pearl.
\newblock \emph{Causality: Models, Reasoning, and Inference}.
\newblock Cambridge University Press, 2 edition, 2009.

\bibitem[Pei et~al.(2026)Pei, Luo, Wang, et~al.]{farm2026}
Haoran Pei, Mingrui Luo, Senbao Wang, et~al.
\newblock {FARM}: Reading failure signals from the internal predictive states
  of a frozen robotic world model.
\newblock arXiv preprint arXiv:2609.11445, 2026.

\bibitem[Pertsch et~al.(2025)Pertsch, Stachowicz, Ichter, et~al.]{pi0fast2025}
Karl Pertsch, Kyle Stachowicz, Brian Ichter, et~al.
\newblock {FAST}: Efficient action tokenization for vision-language-action
  models.
\newblock In \emph{Robotics: Science and Systems ({RSS})}, 2025.

\bibitem[{Physical Intelligence} et~al.(2025)]{pi05_2025}
{Physical Intelligence} et~al.
\newblock $\pi_{0.5}$: a vision-language-action model with open-world
  generalization.
\newblock arXiv preprint arXiv:2504.16054, 2025.

\bibitem[Pumacay et~al.(2024)Pumacay, Singh, Duan, et~al.]{colosseum2024}
Wilbert Pumacay, Ishika Singh, Jiafei Duan, et~al.
\newblock {THE COLOSSEUM}: A benchmark for evaluating generalization for
  robotic manipulation.
\newblock In \emph{Robotics: Science and Systems ({RSS})}, 2024.

\bibitem[Qu et~al.(2025)Qu, Song, Chen, et~al.]{spatialvla2025}
Delin Qu, Haoming Song, Qizhi Chen, et~al.
\newblock {SpatialVLA}: Exploring spatial representations for
  visual-language-action models.
\newblock In \emph{Robotics: Science and Systems ({RSS})}, 2025.

\bibitem[Reed et~al.(2022)Reed, Zolna, Parisotto, et~al.]{gato2022}
Scott Reed, Konrad Zolna, Emilio Parisotto, et~al.
\newblock A generalist agent.
\newblock \emph{Transactions on Machine Learning Research}, 2022.

\bibitem[Ross et~al.(2011)Ross, Gordon, and Bagnell]{dagger2011}
St{\'e}phane Ross, Geoffrey~J. Gordon, and J.~Andrew Bagnell.
\newblock A reduction of imitation learning and structured prediction to
  no-regret online learning, 2011.
\newblock {AISTATS} 2011.

\bibitem[Shcherba et~al.(2026)Shcherba, Abel, Cobo-Briesewitz,
  et~al.]{estimatedontimitate2025}
Denis Shcherba, Adrian Abel, Eckart Cobo-Briesewitz, et~al.
\newblock Estimate, don't imitate: Reusing differentiable state-based policies
  for visuomotor control.
\newblock arXiv preprint arXiv:2609.34018, 2026.

\bibitem[Shi et~al.(2026)Shi, Xie, Liu, et~al.]{memoryvla2025}
Hao Shi, Bin Xie, Yingfei Liu, et~al.
\newblock {MemoryVLA}: Perceptual-cognitive memory in vision-language-action
  models for robotic manipulation.
\newblock In \emph{International Conference on Learning Representations
  ({ICLR})}, 2026.

\bibitem[Tan et~al.(2025)Tan, Dou, Zhao, and Kr{\"a}henb{\"u}hl]{riptvla2025}
Shuhan Tan, Kairan Dou, Yue Zhao, and Philipp Kr{\"a}henb{\"u}hl.
\newblock Interactive post-training for vision-language-action models.
\newblock arXiv preprint arXiv:2505.17016, 2025.

\bibitem[Walker et~al.(2025)Walker, V{\'e}lez, Cabrera,
  et~al.]{frozenforecasting2025}
Jacob~C Walker, Pedro V{\'e}lez, Luisa~Polania Cabrera, et~al.
\newblock Frozen forecasting: A unified evaluation.
\newblock arXiv preprint arXiv:2507.13942, 2025.

\bibitem[Wang et~al.(2024)Wang, Chen, Zhao, and He]{hpt2024}
Lirui Wang, Xinlei Chen, Jialiang Zhao, and Kaiming He.
\newblock Scaling proprioceptive-visual learning with heterogeneous pre-trained
  transformers.
\newblock In \emph{Advances in Neural Information Processing Systems
  ({NeurIPS})}, 2024.

\bibitem[Wu et~al.(2026)Wu, Wang, Lu, et~al.]{lingbotvla2026}
Wei Wu, Fangjing Wang, Fan Lu, et~al.
\newblock From foundation to application: Improving {VLA} models in practice.
\newblock arXiv preprint arXiv:2607.06403, 2026.

\bibitem[Ye et~al.(2024)Ye, Jang, Jeon, Joo, Yang, Peng, Mandlekar, Tan, Chao,
  Lin, Liden, Lee, Gao, Zettlemoyer, Fox, and Seo]{lapa2024}
Seonghyeon Ye, Joel Jang, Byeongguk Jeon, Sejune Joo, Jianwei Yang, Baolin
  Peng, Ajay Mandlekar, Reuben Tan, Yu-Wei Chao, Bill~Yuchen Lin, Lars Liden,
  Kimin Lee, Jianfeng Gao, Luke Zettlemoyer, Dieter Fox, and Minjoon Seo.
\newblock Latent action pretraining from videos.
\newblock arXiv:2410.11758, 2024.

\bibitem[Yuan et~al.(2026{\natexlab{a}})Yuan, Cui, Huang,
  et~al.]{embodiedr1_2025}
Yifu Yuan, Haiqin Cui, Yaoting Huang, et~al.
\newblock {Embodied-R1}: Reinforced embodied reasoning for general robotic
  manipulation.
\newblock In \emph{International Conference on Learning Representations
  ({ICLR})}, 2026{\natexlab{a}}.

\bibitem[Yuan et~al.(2026{\natexlab{b}})Yuan, Huang, Yao,
  et~al.]{embodiedr15_2026}
Yifu Yuan, Yaoting Huang, Xianze Yao, et~al.
\newblock {Embodied-R1.5}: Evolving physical intelligence via embodied
  foundation models.
\newblock arXiv preprint arXiv:2606.11324, 2026{\natexlab{b}}.

\bibitem[Zhao et~al.(2023)Zhao, Kumar, Levine, and Finn]{act2023}
Tony~Z. Zhao, Vikash Kumar, Sergey Levine, and Chelsea Finn.
\newblock Learning fine-grained bimanual manipulation with low-cost hardware.
\newblock In \emph{Robotics: Science and Systems ({RSS})}, 2023.

\bibitem[Zhou et~al.(2019)Zhou, Barnes, Lu, Yang, and Li]{zhou6d}
Yi Zhou, Connelly Barnes, Jingwan Lu, Jimei Yang, and Hao Li.
\newblock On the continuity of rotation representations in neural networks.
\newblock In \emph{CVPR}, 2019.
\newblock arXiv:1812.07035.

\end{thebibliography}
}

\clearpage
\appendix
\setcounter{table}{0}
\renewcommand{\thetable}{S\arabic{table}}
\renewcommand{\theHtable}{S\arabic{table}}
\setcounter{figure}{0}
\renewcommand{\thefigure}{S\arabic{figure}}
\renewcommand{\theHfigure}{S\arabic{figure}}
\maketitlesupplementary

This supplement gives the details behind the main paper. Section and equation numbers refer to the main paper; supplementary tables carry the prefix S.

\section{Per-seed, per-suite and per-task results}
Table~\ref{tab:suites} gives the official success counts of the three training seeds for every benchmark, suite, and task, and the means summarized in Table~1 and Sec.~4.2.

\begin{table}[!ht]
\centering
\caption{Official successes per training seed ($n$ episodes per seed) and mean success rate (\%).}
\label{tab:suites}
\small
\setlength{\tabcolsep}{3pt}
\begin{tabular}{lrrrrr}
\toprule
Suite / task & $n$ & Seed 0 & Seed 1 & Seed 2 & Mean (\%) \\
\midrule
\multicolumn{6}{l}{\emph{WidowX}} \\
spoon & 24 & 19 & 22 & 19 & 83.3 \\
carrot & 24 & 21 & 22 & 17 & 83.3 \\
stack\_cube & 24 & 20 & 20 & 23 & 87.5 \\
eggplant & 24 & 13 & 16 & 12 & 56.9 \\
all & 96 & 73 & 80 & 71 & 77.8 \\
\midrule
\multicolumn{6}{l}{\emph{Google Visual Matching}} \\
pick coke can & 300 & 261 & 264 & 250 & 86.1 \\
move near & 240 & 188 & 198 & 200 & 81.4 \\
drawer & 216 & 179 & 177 & 179 & 82.6 \\
put in drawer & 108 & 95 & 88 & 92 & 84.9 \\
four-task mean (\%) & -- & 84.0 & 83.5 & 83.7 & 83.7 \\
\midrule
\multicolumn{6}{l}{\emph{Google Variant Aggregation}} \\
pick coke can & 675 & 535 & 537 & 538 & 79.5 \\
move near & 480 & 380 & 375 & 355 & 77.1 \\
drawer & 378 & 276 & 267 & 261 & 70.9 \\
put in drawer & 189 & 152 & 134 & 145 & 76.0 \\
four-task mean (\%) & -- & 78.0 & 74.8 & 74.9 & 75.9 \\
\midrule
\multicolumn{6}{l}{\emph{LIBERO}} \\
libero\_10 & 500 & 470 & 426 & 448 & 89.6 \\
goal & 500 & 430 & 446 & 445 & 88.1 \\
object & 500 & 500 & 494 & 499 & 99.5 \\
spatial & 500 & 493 & 488 & 493 & 98.3 \\
all & 2000 & 1893 & 1854 & 1885 & 93.9 \\
\midrule
\multicolumn{6}{l}{\emph{LIBERO-90}} \\
all & 4500 & 4100 & 4029 & 4090 & 90.5 \\
\bottomrule
\end{tabular}
\end{table}

\section{Offline error versus closed-loop success}
Table~\ref{tab:observation} supports the first finding of Sec.~3.1.

\begin{table}[!ht]
\centering
\caption{Lower offline error does not imply higher task success. Position errors are medians on the same validation frames. Task success is measured on the 96 official WidowX episodes without the refiner, with one run per head. On LIBERO the two heads differ by at most 8 successes out of 2000 episodes.}
\label{tab:observation}
\small
\setlength{\tabcolsep}{3pt}
\begin{tabular}{lccc}
\toprule
 & \multicolumn{2}{c}{Offline median error (mm)} & Closed loop \\
\cmidrule(lr){2-3}
Readout head & End effector & Object & (of 96) \\
\midrule
from-scratch ViT & 3.05 & 2.10 & 66 \\
frozen tower & 3.77 & 2.50 & 80 \\
\bottomrule
\end{tabular}
\end{table}

\section{Training stages, components and settings}
Table~\ref{tab:stages} lists the three training stages of Sec.~3.5 and Table~\ref{tab:compute} the trained components of Sec.~3.4. The state policy minimizes Eq.~(1) with $\lambda_{\mathrm{cl}} = \lambda_{\mathrm{te}} = 0.1$; frames of WidowX, Google, and LIBERO (with LIBERO-90) are sampled with relative weights $3:1.25:1.5$. It is trained with AdamW (weight decay $10^{-4}$), a linear warm-up over 1000 steps followed by cosine decay, and gradient-norm clipping at 1. The readout head and the refiner are trained with AdamW (weight decay 0.01).

\begin{table}[!ht]
\centering
\caption{Separately trained stages, with no gradients passed between them. Cost is the elapsed training time on one RTX A6000 shared with other jobs.}
\label{tab:stages}
\small
\setlength{\tabcolsep}{1.5pt}
\begin{tabular}{>{\raggedright\arraybackslash}p{0.8in}>{\raggedright\arraybackslash}p{1.1in}>{\raggedright\arraybackslash}p{1.2in}}
\toprule
Stage & Supervision & Output (cost) \\
\midrule
Dynamics prediction module & positions & learned dynamics \mbox{(seconds--minutes)} \\
\addlinespace[4pt]
Readout + refiner & physical-unit states, grounding aux. & 11.26M + 1.72M \mbox{(3.7~h + 11~min)} \\
\addlinespace[4pt]
Shared policy & action chunks, Eqs.~(1)--(3) & 4.21M \mbox{(2.1~h)} \\
\bottomrule
\end{tabular}
\end{table}

\begin{table}[!ht]
\centering
\caption{Trained components; the 4B backbone stays frozen. Params are trainable parameters; all three networks use learning rate $3\times10^{-4}$.}
\label{tab:compute}
\footnotesize
\setlength{\tabcolsep}{3pt}
\begin{tabular}{lccc}
\toprule
Component & Params & Layers $\times$ width & Steps $\times$ batch \\
\midrule
Readout head & 11.3M & 4 $\times$ 384 & 200k $\times$ 64 \\
State policy & 4.2M & 4 $\times$ 256 & 100k $\times$ 512 \\
Refiner (WidowX only) & 1.7M & 3 $\times$ 192 & 12k $\times$ 128 \\
\midrule
Total trained & 17.2M & \multicolumn{2}{l}{0.4\% of the 4B backbone} \\
\bottomrule
\end{tabular}
\end{table}

\section{LIBERO-Plus results by level and suite}
Table~\ref{tab:lpdetail} breaks the robot-initial-state result of Sec.~4.4 down by difficulty level and by suite.

\begin{table}[!ht]
\centering
\caption{LIBERO-Plus results under changes to the robot's initial state, without training on these changes. Successes are shown by difficulty level and suite, with one trial per instance.}
\label{tab:lpdetail}
\small
\setlength{\tabcolsep}{3pt}
\begin{tabular}{lrrr}
\toprule
 & Successes & Instances & Success (\%) \\
\midrule
\multicolumn{4}{l}{\emph{By difficulty level}} \\
Level 1 & 197 & 248 & 79.4 \\
Level 2 & 196 & 292 & 67.1 \\
Level 3 & 229 & 374 & 61.2 \\
Level 4 & 117 & 285 & 41.1 \\
Level 5 & 116 & 351 & 33.0 \\
\midrule
\multicolumn{4}{l}{\emph{By suite}} \\
spatial & 254 & 350 & 72.6 \\
object & 247 & 398 & 62.1 \\
goal & 206 & 409 & 50.4 \\
libero\_10 & 148 & 393 & 37.7 \\
\midrule
all perturbed & 855 & 1550 & 55.2 \\
unperturbed originals & 39 & 40 & 97.5 \\
\bottomrule
\end{tabular}
\end{table}

\section{Development suites and state-input settings}
The development suites in Sec.~4.3 are separate from the official evaluation episodes. WidowX uses three sets: c and d, with 96 newly sampled layouts each, and hole4, with the 24 layout definitions of each task, object positions shifted by up to 8~mm, and official object orientations. Together they contain 288 episodes per seed. The action-head comparisons in Table~\ref{tab:heads} replace hole4 with hole3, which uses the same layouts with random source-object orientations. Google has 144 episodes (16 for each of nine tasks), LIBERO 200 (five newly sampled initial states for each of 40 tasks), and LIBERO-90 450 (five for each of 90 tasks). Tables~\ref{tab:ladder}--\ref{tab:subst}, \ref{tab:readouts}, and~\ref{tab:fail} use these suites. Entries give success counts for the three training seeds, with the mean success rate (\%) in parentheses.

\begin{table*}[!t]
\centering
\caption{Success counts for each state-input setting and training seed on the development suites, corresponding to the first three rows of Table~5.}
\label{tab:ladder}
\footnotesize
\setlength{\tabcolsep}{4pt}
\begin{tabular}{lcccc}
\toprule
Level & WidowX (of 288) & Google (of 144) & LIBERO (of 200) & LIBERO-90 (of 450) \\
\midrule
State level (true objects) & 247 / 257 / 255 (87.8) & 139 / 128 / 138 (93.8) & 191 / 192 / 188 (95.2) & 398 / 389 / 399 (87.9) \\
Vision level (deployed) & 227 / 226 / 218 (77.7) & 129 / 134 / 133 (91.7) & 185 / 181 / 188 (92.3) & 400 / 393 / 402 (88.5) \\
Masked controller dimensions & 176 / 188 / 164 (61.1) & 129 / 123 / 132 (88.9) & 49 / 45 / 54 (24.7) & 65 / 59 / 58 (13.5) \\
\bottomrule
\end{tabular}
\end{table*}

\section{Joint training and policy variants}
Table~\ref{tab:joint} gives success counts for each training seed in the component comparisons of Table~5. Table~\ref{tab:variants} lists further policy variants evaluated on the same suites. The deployed policy uses one learned query to read the instruction tokens; the variants either pass all instruction tokens directly to the policy or use four queries. The task-index control replaces the instruction with a task index. Wait relabeling replaces the action labels for hovering before the first descent (18\% of the WidowX samples) with the descent action chunk. Closed-gripper augmentation sets the gripper state in 30\% of the pre-grasp samples to fully closed while keeping their action labels unchanged.

\begin{table*}[!t]
\centering
\caption{Success counts for the component comparisons in Table~5, evaluated at state level with three training seeds.}
\label{tab:joint}
\footnotesize
\setlength{\tabcolsep}{4pt}
\begin{tabular}{lcccc}
\toprule
Variant & WidowX (of 288) & Google (of 144) & LIBERO (of 200) & LIBERO-90 (of 450) \\
\midrule
Deployed (shared head, weights $3:1.25:1.5$) & 247 / 257 / 255 (87.8) & 139 / 128 / 138 (93.8) & 191 / 192 / 188 (95.2) & 398 / 389 / 399 (87.9) \\
Equal embodiment weights & 219 / 211 / 217 (74.9) & 137 / 140 / 134 (95.1) & 184 / 189 / 191 (94.0) & 403 / 394 / 394 (88.2) \\
One output head per embodiment & 257 / 248 / 250 (87.4) & 136 / 133 / 135 (93.5) & 186 / 192 / 193 (95.2) & 389 / 404 / 400 (88.4) \\
WidowX data only & 259 / 265 / 263 (91.1) & -- & -- & -- \\
Google data only & -- & 140 / 140 / 141 (97.5) & -- & -- \\
LIBERO and LIBERO-90 data only & -- & -- & 192 / 176 / 193 (93.5) & 397 / 387 / 390 (87.0) \\
\bottomrule
\end{tabular}
\end{table*}

\begin{table*}[!t]
\centering
\caption{Further policy variants per training seed (state level, successes).}
\label{tab:variants}
\footnotesize
\setlength{\tabcolsep}{4pt}
\begin{tabular}{lcccc}
\toprule
Variant & WidowX (of 288) & Google (of 144) & LIBERO (of 200) & LIBERO-90 (of 450) \\
\midrule
Deployed (one learned query) & 247 / 257 / 255 (87.8) & 139 / 128 / 138 (93.8) & 191 / 192 / 188 (95.2) & 398 / 389 / 399 (87.9) \\
\midrule
Task-index control (reads a task index) & 257 / 251 / 253 (88.1) & 139 / 137 / 135 (95.1) & 196 / 194 / 193 (97.2) & 394 / 403 / 398 (88.5) \\
All instruction tokens (per-token) & 230 / 248 / 244 (83.6) & 138 / 134 / 133 (93.8) & 190 / 196 / 189 (95.8) & 403 / 406 / 390 (88.8) \\
Four learned queries & 235 / 255 / 252 (85.9) & 137 / 139 / 133 (94.7) & 199 / 192 / 194 (97.5) & 399 / 403 / 396 (88.7) \\
One query, extra eggplant demonstrations & 241 / 227 / 229 (80.7) & 135 / 136 / 134 (93.8) & 200 / 188 / 190 (96.3) & 400 / 390 / 402 (88.3) \\
One query, MSE motion loss & 264 / 263 / 268 (92.0) & 140 / 139 / 133 (95.4) & 185 / 188 / 199 (95.3) & 400 / 388 / 398 (87.9) \\
One query, wait-relabeled labels & 269 / 265 / 266 (92.6) & 138 / 135 / 138 (95.1) & 186 / 188 / 192 (94.3) & 392 / 389 / 397 (87.3) \\
Wait-relabeled labels and closed-gripper augmentation & 273 / 264 / 275 (94.0) & 134 / 138 / 136 (94.4) & 189 / 191 / 188 (94.7) & 391 / 386 / 397 (87.0) \\
\bottomrule
\end{tabular}
\end{table*}

\section{Execution horizon and tolerance to state noise}
Table~\ref{tab:horizon} compares replanning after 1, 4, or all 8 steps of an action chunk. Table~\ref{tab:noise} gives the values in Fig.~5 and the results of adding rotation noise to object inputs during training (6$^\circ$ for every object). Position noise is specified by its standard deviation along each axis; yaw noise is specified in degrees.

\begin{table}[!ht]
\centering
\caption{Replanning interval on WidowX (state level): mean \% (successes of the three seeds, of 288 each). Eight steps is the whole chunk.}
\label{tab:horizon}
\footnotesize
\setlength{\tabcolsep}{3pt}
\begin{tabular}{lcc}
\toprule
Replan after & Deployed & MSE control \\
\midrule
8 steps & 87.8 (247/257/255) & 92.0 (264/263/268) \\
4 steps & 81.9 (234/251/223) & 89.1 (256/258/256) \\
1 step & 62.7 (144/200/198) & 74.2 (205/229/207) \\
\bottomrule
\end{tabular}
\end{table}

\begin{table}[!ht]
\centering
\caption{WidowX (state level, 864 episodes) under Gaussian noise on the object states.}
\label{tab:noise}
\footnotesize
\setlength{\tabcolsep}{4pt}
\begin{tabular}{lcccc}
\toprule
Position noise (mm) & 0 & 3 & 6 & 10 \\
\midrule
Deployed, success (\%) & 87.8 & 85.9 & 71.4 & 49.1 \\
Deployed, successes & 759 & 742 & 617 & 424 \\
\midrule
Yaw noise ($^\circ$) & 0 & 5 & 10 & 20 \\
\midrule
Deployed, success (\%) & 87.8 & 86.7 & 83.4 & 69.3 \\
Deployed, successes & 759 & 749 & 721 & 599 \\
$6^\circ$-noise training, success (\%) & 85.4 & -- & 81.4 & 70.3 \\
$6^\circ$-noise training, successes & 738 & -- & 703 & 607 \\
\bottomrule
\end{tabular}
\end{table}

\section{Per-dimension substitution in detail}
Table~\ref{tab:subst} expands the replacement tests in Table~3. All tests use the same 864 WidowX episodes, the three deployed policy seeds, and vision-level inputs. Net counts failures changed to successes minus successes changed to failures, compared with the run without replacement. Flips counts all episodes whose outcome changes. Robot side includes the hand pose, gripper opening, and controller target. Three control tests provide no new state information: replacing the unused target-object orientation with its true value, and adding 0.1 or 1~mm random noise to object positions. Their net changes are 0, +1, and +20 successes, respectively.

\begin{table}[!ht]
\centering
\caption{Substitutions on WidowX. Unsubstituted: 77.7\% (671 of 864).}
\label{tab:subst}
\footnotesize
\setlength{\tabcolsep}{2.5pt}
\begin{tabular}{lcccc}
\toprule
Ground truth for & Succ.\ (\%) & Net & Flips & Net per seed \\
\midrule
0.1 mm jitter (control) & 77.8 & +1 & 111 & +2/0/$-1$ \\
1 mm jitter (control) & 80.0 & +20 & 100 & +8/+9/+3 \\
Robot side & 77.3 & $-3$ & 181 & +1/$-1$/$-3$ \\
Both object positions & 81.6 & +34 & 126 & +8/+14/+12 \\
Both object orientations & 82.2 & +39 & 153 & +13/+7/+19 \\
Both object poses & 85.0 & +63 & 169 & +15/+21/+27 \\
Objects and robot side & 77.8 & +1 & 227 & $-6$/+7/0 \\
Grasped-object position & 81.5 & +33 & 133 & +10/+7/+16 \\
Grasped-object orientation & 82.2 & +39 & 153 & +13/+7/+19 \\
Target-object position & 76.4 & $-11$ & 93 & $-3$/$-4$/$-4$ \\
Target-object orientation & 77.7 & 0 & 0 & 0/0/0 \\
Object $x$ positions & 80.2 & +22 & 126 & +5/+7/+10 \\
Object $y$ positions & 80.6 & +25 & 141 & 0/+15/+10 \\
Object $z$ positions & 78.2 & +5 & 113 & $-3$/+9/$-1$ \\
\bottomrule
\end{tabular}
\end{table}

\section{Action-head variants}
The flow-matching head generates an 8-step motion chunk from Gaussian noise. It has three residual blocks of width 256, with adaptive layer normalization conditioned on pooled state-policy features. Training samples flow time uniformly and minimizes the mean squared error (MSE) of the predicted velocity; inference uses ten Euler steps. Gripper-closure and termination outputs remain logits trained with the same cross-entropy losses. The deterministic residual-MLP head uses the same network and Huber regression. Both variants use the same data, training steps, batch sequence, and robot sampling weights as the regression policy. Official evaluations also use the same readout head and refiner. All these policies take a task index as input.

\begin{table*}[!t]
\centering
\caption{Action heads trained with the same data and settings. State level: success counts on 1082 development-suite episodes per seed. Official: change in seed-0 success count relative to the regression head, with the change in percentage points in parentheses. Each policy is evaluated once; the benchmarks contain 96, 864, 1722, 2000, and 4500 episodes.}
\label{tab:heads}
\footnotesize
\setlength{\tabcolsep}{5pt}
\begin{tabular}{lcccccc}
\toprule
Head & State level & \multicolumn{5}{c}{Official, seed 0: change against the regression head} \\
\cmidrule(lr){3-7}
 & & WidowX & Google VM & Google VA & LIBERO & LIBERO-90 \\
\midrule
Regression head (control) & 983 / 988 / 979 & \multicolumn{5}{c}{reference} \\
Flow-matching head & 967 / 975 / 980 & $-2$ ($-2.1$) & $-8$ ($-0.9$) & $-57$ ($-3.3$) & $-146$ ($-7.3$) & $-282$ ($-6.3$) \\
Residual-MLP head (deterministic) & 980 (one seed) & -- & -- & -- & -- & -- \\
\bottomrule
\end{tabular}
\end{table*}

\section{Readout variants}
Table~\ref{tab:readouts} compares readout heads trained with the same settings and seed and used with the same state policy. The grounding branch retains the base model's task of locating objects in 2D images as auxiliary supervision (Sec.~3.3). The final training setup adds two grounding datasets to the initial one.

\begin{table}[!ht]
\centering
\caption{Success counts for readout variants used with the same policy: vision-level inputs, development suites, and one readout training seed.}
\label{tab:readouts}
\footnotesize
\setlength{\tabcolsep}{2.5pt}
\begin{tabular}{lccccc}
\toprule
Readout head & WX & Google & LIBERO & L-90 & Total \\
 & (288) & (144) & (200) & (450) & (1082) \\
\midrule
No grounding branch & 246 & 135 & 191 & 402 & 974 \\
+ FSD points & 246 & 131 & 193 & 402 & 972 \\
+ RoboRefIt, HANDAL (final) & 236 & 131 & 191 & 400 & 958 \\
\bottomrule
\end{tabular}
\end{table}

\section{Loss-function and latent-action comparisons}
Table~\ref{tab:loss} compares the two loss functions used for the MSE comparison in Table~1. The deployed model trains the motion head with the Huber loss in Eq.~(2). The comparison sets Huber $\delta$ to 100, making the loss quadratic over the action range, as in MSE. All other settings are identical.

\begin{table*}[!t]
\centering
\caption{Loss-function comparison on official benchmarks, with one result per training seed and the overall mean (\%). Google rows give four-task mean success rates (\%); other rows give success counts.}
\label{tab:loss}
\footnotesize
\setlength{\tabcolsep}{5pt}
\begin{tabular}{lcc}
\toprule
Benchmark & Huber (deployed) & MSE control \\
\midrule
WidowX (of 96) & 73 / 80 / 71 (77.8) & 76 / 77 / 73 (78.5) \\
Google VM & 84.0 / 83.5 / 83.7 (83.7) & 83.0 / 84.0 / 82.9 (83.3) \\
Google VA & 78.0 / 74.8 / 74.9 (75.9) & 76.8 / 75.8 / 76.6 (76.4) \\
LIBERO (of 2000) & 1893 / 1854 / 1885 (93.9) & 1824 / 1843 / 1926 (93.2) \\
LIBERO-90 (of 4500) & 4100 / 4029 / 4090 (90.5) & 4057 / 4041 / 4043 (89.9) \\
\bottomrule
\end{tabular}
\end{table*}

Table~\ref{tab:latent} gives the official success counts for the latent-action comparison in Table~1. It keeps the frozen backbone, the cached frames from the state policy's seven datasets (106k training frames across four suites, Table~\ref{tab:data}), the readout decoder (width 384, four layers), and the policy transformer, instruction query, output head, loss, and sampling weights. Nine learned queries replace the state queries and produce latent features instead of explicit object-state tokens. The network is trained end to end with the action loss for 200k steps (15.42M parameters). Variant A uses proprioception where the official interface provides it (LIBERO). Variant B also uses the deployed system's robot-state vector on WidowX and Google, supplied by the dynamics prediction module at run time. These variants are labeled Arm A and Arm B in the table.

\begin{table*}[!t]
\centering
\caption{Latent-action control, official successes per training seed; the last column is the deployed system without the WidowX refiner.}
\label{tab:latent}
\footnotesize
\setlength{\tabcolsep}{5pt}
\begin{tabular}{lccc}
\toprule
Benchmark (episodes per seed) & Arm A & Arm B & Deployed, no refiner \\
\midrule
WidowX (96) & 6 / 3 / 9 & 10 / 6 / 15 & 67 / 82 / 73 \\
Google VM (864) & 177 / 191 / 178 & 113 / 213 / 221 & -- \\
Google VA (1722) & 342 / 288 / 290 & 162 / 342 / 295 & -- \\
LIBERO (2000) & 474 / 597 / 600 & -- & -- \\
LIBERO-90 (4500) & 991 / 1234 / 1284 & -- & -- \\
\bottomrule
\end{tabular}
\end{table*}

\section{WidowX failures of the deployed policy}
Table~\ref{tab:fail} groups the deployed policy's 105 failures by task in the state-level WidowX development set (864 episodes). It also gives the median hand height above the object at the first gripper-closing command, separately for successful and failed episodes (mm). In all four tasks, the first gripper-closing command is issued farther above the object in failed episodes than in successful ones. For eggplant, 61 of 216 episodes fail: 45 reach the step limit, usually with the gripper closed without holding the object, and 16 end early because the policy predicts termination. In the eggplant teacher episodes the first closing command comes 11.2~mm above the object (10th and 90th percentile 4.4 and 15.7~mm). The teacher descends in one step of $-35$~mm after a hover of about six steps (median); the Huber loss with $\delta=0.2$ learns the median of this timing mixture, and on the training states the policy's descent over the chunk sums to about $-30$~mm against $-40$~mm for the teacher.

\begin{table}[!ht]
\centering
\caption{Failures and hand height above the object at the first closing command (WidowX, state level, deployed policy, 864 episodes).}
\label{tab:fail}
\footnotesize
\setlength{\tabcolsep}{4pt}
\begin{tabular}{lccc}
\toprule
Task & Failures & Success (mm) & Failure (mm) \\
\midrule
spoon & 22 & 13 & 26 \\
carrot & 14 & 9 & 30 \\
stack\_cube & 8 & 9 & 35 \\
eggplant & 61 & 14--15 & 32 \\
\bottomrule
\end{tabular}
\end{table}

\section{Training data}
Table~\ref{tab:data} lists the training data behind the Data paragraph of Sec.~4.1. The state policy trains on the seven datasets marked in its column, 13,223 episodes (the 13k of the main paper). The readout head (Sec.~3.3) trains on the same seven datasets, on seven further datasets (3,965 episodes: 907 teacher demonstrations with head tilt and 3,058 recorded rollouts), and on 56,790 real images with 2D point labels; the seven shared datasets account for 106,169 of its 161,666 cached frames. A separate set of 79 WidowX episodes is used only for validation. Rollout datasets are collected by running a trained system in the simulator and labeling each frame with the simulator's true state. The two appearance-variation datasets run the state-level policy with random backgrounds, lighting, and cabinet colours.

\begin{table*}[!t]
\centering
\caption{Training data. Episodes are all episodes of a dataset, held-out validation episodes included; frames are the readout's cached training frames (images for the grounding sets). The state policy trains on the datasets marked $\bullet$; the readout head trains on all rows.}
\label{tab:data}
\footnotesize
\setlength{\tabcolsep}{4pt}
\begin{tabular}{llrrc}
\toprule
Dataset & Content & Episodes & Frames & Policy \\
\midrule
\multicolumn{5}{l}{\emph{WidowX}} \\
widowx & teacher demonstrations & 1,366 & 18,676 & $\bullet$ \\
widowx\_ext & teacher demonstrations, extension & 612 & 9,222 & $\bullet$ \\
widowx\_roll & closed-loop rollouts of earlier systems & 508 & 9,510 &  \\
\addlinespace[3pt]
\multicolumn{5}{l}{\emph{Google}} \\
google & teacher demonstrations & 2,431 & 16,416 & $\bullet$ \\
google\_ext & teacher demonstrations, move-near extension & 743 & 8,727 & $\bullet$ \\
google\_ext2 & teacher demonstrations, other extension tasks & 1,571 & 23,050 & $\bullet$ \\
google\_tilt & teacher demonstrations, head tilt within $\pm0.25$~rad & 907 & 9,267 &  \\
google\_roll & closed-loop rollouts of earlier systems & 285 & 7,059 &  \\
google\_roll2 & closed-loop rollouts of earlier systems & 153 & 3,326 &  \\
google\_roll3 & closed-loop rollouts of earlier systems & 112 & 2,287 &  \\
google\_aug & state-level rollouts, random background, lighting, cabinet colour & 960 & 11,313 &  \\
google\_aug2 & as google\_aug, wider ranges, head tilt within $\pm0.2$~rad, apple task & 1,040 & 12,735 &  \\
\addlinespace[3pt]
\multicolumn{5}{l}{\emph{LIBERO}} \\
libero & official human demonstrations & 2,000 & 15,126 & $\bullet$ \\
libero90 & official human demonstrations & 4,500 & 14,952 & $\bullet$ \\
\midrule
fsd, roborefit, handal & real images with 2D point labels (32,790, 12,000, 12,000) & -- & 56,790 & \\
\midrule
Total, state policy & & 13,223 & -- & \\
Total, readout head & & 17,188 & 161,666 & \\
\bottomrule
\end{tabular}
\end{table*}

\end{document}